\documentclass[11pt]{article}
\PassOptionsToPackage{table}{xcolor}
\usepackage[preprint]{acl}
\usepackage{times}
\usepackage{latexsym}

\usepackage[T1]{fontenc}

\usepackage[utf8]{inputenc}

\usepackage{microtype}

\usepackage{inconsolata}

\usepackage{graphicx}
\usepackage{subcaption}

\usepackage{booktabs}
\usepackage{xcolor}
\usepackage{multirow}
\usepackage{makecell}
\usepackage{amsmath}
\usepackage{array}

\usepackage{amssymb}

\usepackage{amsthm}

\hypersetup{
  pdftitle={Can Large Language Models Learn to Infer Changing Latent States?},
  pdfauthor={Shizhen Li et al.},
  pdfsubject={Inference over dynamic latent states},
  pdfkeywords={dynamic Bayesian inference, belief updating, large language models}
}
\title{Can Large Language Models Learn to Infer Changing Latent States?}

\author{
Shizhen Li,
Yuyin Lu,
Yanghui Rao\thanks{Corresponding author}
\\
School of Computer Science and Engineering, 
Sun Yat-sen University, Guangzhou, China
\\
\texttt{\{lishzh57, luyy37\}@mail2.sysu.edu.cn}
\\
\texttt{raoyangh@mail.sysu.edu.cn}
}

\begin{document}
\maketitle
\begin{abstract}
When a latent state can change, inferring its current value
requires weighing past observations against new evidence. We
investigate whether large language models (LLMs) can acquire
this ability by imitating the decisions of a dynamic Bayesian
teacher. Using flight recommendation as a controlled setting,
we show that models trained on interactions with at most one
preference change generalize to longer interactions with
multiple changes, hotel recommendation, and product selection
on WebShop. When observations conflict, the models weigh
evidence according to both its strength and timing. To better
understand the beliefs underlying these decisions, we
introduce explicit posterior supervision, which improves the
accuracy of the models' belief reports. We further find that
their internal representations encode information about the
teacher's posterior and that transferring activations between
models systematically moves their decisions toward those of
the donor. These findings suggest that LLMs can acquire
the ability to perform approximate dynamic Bayesian
inference.
\end{abstract}

\section{Introduction}

Reasoning about the world often requires inferring
latent states that cannot be directly observed.
People form beliefs about these states by
continuously accumulating and integrating observational
evidence, and use these beliefs to guide reasoning and
decision-making. However, the latent states of the
real world can be dynamic rather than stationary.
When a state changes, earlier and more recent observations
may support different conclusions about the current state.
Effective inference therefore requires more than
accumulating evidence: it also requires revising
existing beliefs in response to new observations,
enabling reasoning to remain aligned with an evolving
world.

Recent studies have demonstrated that LLMs can acquire
Bayesian reasoning capabilities through learning from
Bayesian reference models \citep{tsvilodub2026bayesian}.
For example, by imitating a Bayesian teacher's recommendations,
LLMs can learn to infer a user's preferences from successive
choices \citep{qiu2026teaching}. In this setting, the model's
beliefs evolve while the underlying preferences remain fixed.
It remains unclear whether LLMs can also learn to track a
latent state that itself changes over time.

Dynamic latent-state inference introduces an additional
challenge beyond accumulating evidence about stationary
states. As the latent state changes, historical
observations may become less representative of the
current state. An agent must therefore account for
potential changes in the latent state when updating
its beliefs, rather than treating all observations as
evidence about an unchanged state \citep{glaze2015normative,murphy2021adaptive,barendregt2022rules}. Understanding whether
LLMs can acquire this capability is important for
establishing the boundaries of dynamic Bayesian
reasoning.

\begin{figure*}[t]
    \centering
    \includegraphics[width=\textwidth]{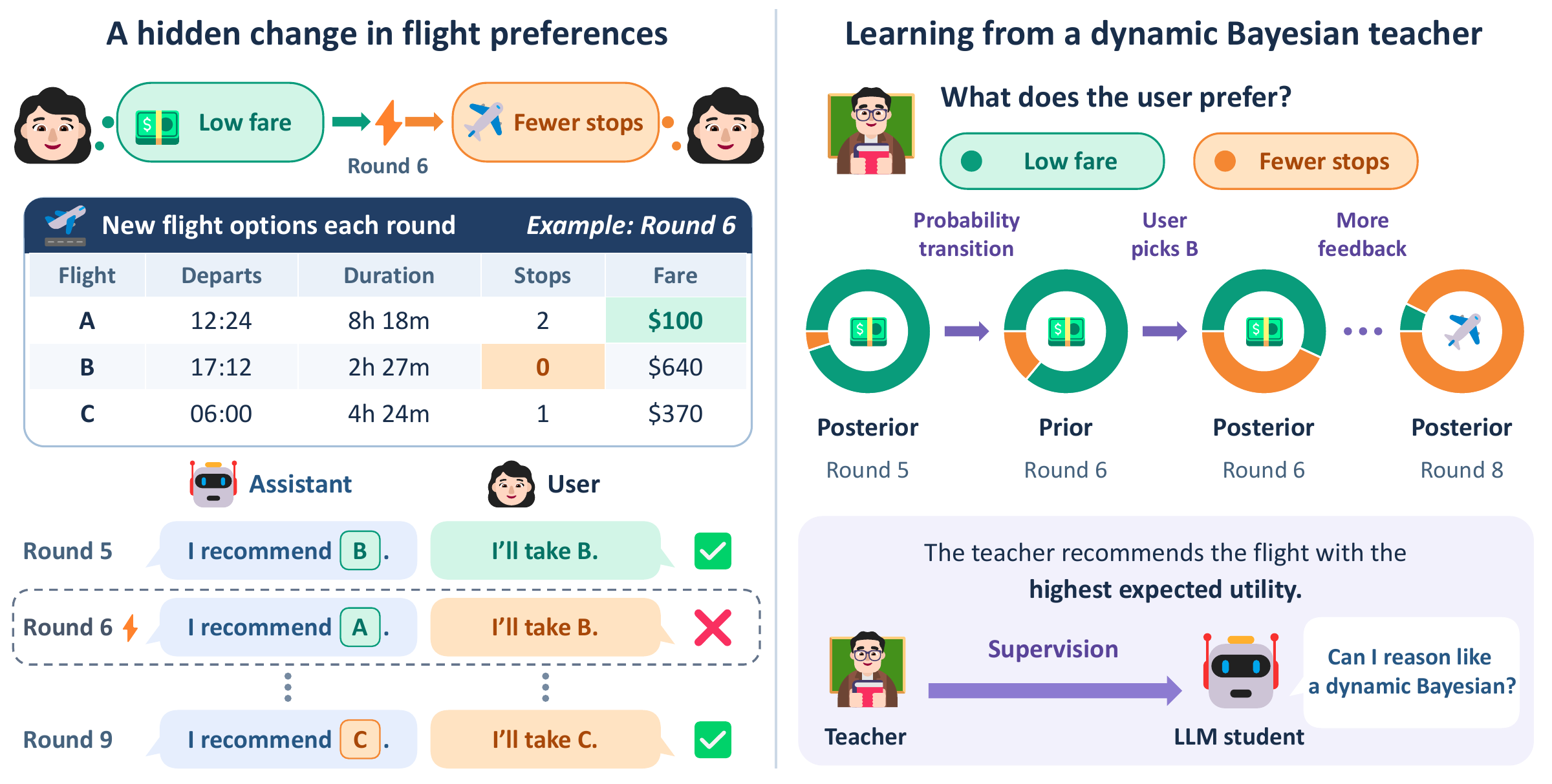}
    \caption{The assistant sees menus and choices, but the change from low fares to fewer stops is hidden (left).
The dynamic Bayesian teacher allows for changes between rounds and updates its beliefs after feedback.
The student imitates its recommendations (right). Only two possible preferences are shown.}
    \label{fig:overview}
\end{figure*}

We use multi-turn flight recommendation as a controlled
setting for studying dynamic latent states. We develop a
framework for generating interactions in which
users' latent preferences can change over time
(Figure~\ref{fig:overview}). The assistant observes neither
the latent preference states nor their change points.
We use this framework to construct dynamic datasets for
flight recommendation, hotel recommendation, and product
selection using real product listings from WebShop
\citep{yao2022webshop}. We introduce a dynamic Bayesian
reference model to characterize inference over changing
latent states and train LLM students to imitate its decisions.
Although trained only on flight interactions with at most one
preference change, these students generalize to longer
interactions involving multiple changes, as well as to hotel
recommendation and product selection on WebShop, where
explicitly modeling the space of user preferences is
difficult.

This generalization suggests that students learn to adjust
how they weigh evidence as the underlying state changes. In
controlled interactions, we find that their responses to
conflicting observations depend on both the strength and
timing of the evidence. Explicit supervision over the
teacher's posterior marginals improves students' belief
reports and the accuracy of an external rule that uses them,
but not students' direct recommendations. We further
examine how students represent beliefs internally and
how these representations influence decisions. We find that
the teacher's posterior marginals can be decoded from
students' internal representations and that transferring
activations between students systematically moves the
recipient's decisions toward the donor's. Together, these
findings extend research on Bayesian reasoning in LLMs from
inference over stationary latent states to inference over
dynamic ones.

\section{Background and Motivation}
\label{sec:background}
\subsection{Related Work}

\paragraph{Bayesian reasoning in language models.}
LLMs can approximate Bayesian updates
\citep{xie2022implicit,gupta2025coin} and infer preferences
from interactions \citep{lin2022rewards,zhao2025prefeval}.
Beliefs can evolve even when the state is fixed. When the
state itself can change, models must learn how much weight
to give earlier observations.

\paragraph{Inference in changing environments.}
The probability of change influences the weight of past evidence
\citep{adams2007online,nassar2010delta,glaze2015normative}.
When changes go unannounced \citep{dudley2026regime},
assistants may rely on outdated preferences \citep{li2026horizonbench}.
Identical predictions can
mask differences in how models weigh new evidence \citep{li2026same}.

\paragraph{Belief representations and decisions.}
Internal representations can reveal what models believe
\citep{shai2024belief,bigelow2026stories} and how beliefs guide
decisions \citep{tsvilodub2026bayesian}. On BayesBench, better latent-state estimates do not reliably improve predictions \citep{samanta2026bayesbench}.
Recent work distills beliefs alongside negotiation actions
\citep{cui2026bond} or questioning strategies \citep{li2026variational}.
We study how these representations guide decisions as the
latent state changes.

\subsection{Preference Inference through Interaction}
\label{sec:setting}

We adapt the flight recommendation task of \citet{lin2022rewards},
using the Flight-4D attribute grid, preference weights, and
shared held-out menus from the data released by \citet{qiu2026teaching}.
An \emph{interaction trajectory} (trajectory) records the
sequence of exchanges between the assistant and a user.
At each \emph{interaction round} (round) $t$, we present a fresh
menu $X_t=(x_{t,1},x_{t,2},x_{t,3})$ of three flights drawn
uniformly without replacement from the discrete attribute grid.
In Flight-4D, the assistant sees departure time, duration,
number of stops, and price in their original units.
For utility calculations, we linearly map the minimum and
maximum of each attribute's fixed grid to 0 and 1.
Departure time, duration, and price each take 11 equally
spaced values from 0 to 1 in steps of 0.1. Flights with
zero, one, or two stops receive values of 0, 0.5, or 1,
respectively.
The user's latent preference
$z_t$ assigns a weight to each normalized attribute in $\phi(x)$,
giving the flight utility
\begin{equation}
    U(z_t,x) = z_t^\top \phi(x).
    \label{eq:utility}
\end{equation}
We use weights in
$\{-1,-0.5,0,0.5,1\}$ and exclude the all-zero vector,
leaving $5^4-1=624$ preference hypotheses in Flight-4D
and, more generally, $5^d-1$ for $d$ attributes.

At a \emph{preference change}, the current state is replaced by
a different state drawn uniformly from the eligible alternatives.
The assistant recommends $\hat a_t$ given $X_t$ and the preceding
history. The user responds according to their own choice $o_t$.
The assistant observes neither $z_t$ nor the change times.
The resulting history is
\[
    \mathcal{H}_t = \big((X_k,\hat{a}_k,o_k)\big)_{k=1}^{t}.
\]
We evaluate accuracy on 20 held-out menus after feedback at
each evaluation point. We score the fraction of
recommendations that maximize the user's utility under $z_t$. All trajectories within a given Flight or Hotel setting
share the same held-out menus.
These questions and answers never enter the
trajectory. Appendix~\ref{app:prompts} gives the prompt templates.

\subsection{Earlier Evidence After a Preference Change}
\label{sec:motivation}


\begin{figure*}[t]
    \centering
    \includegraphics[width=0.95\textwidth, keepaspectratio]{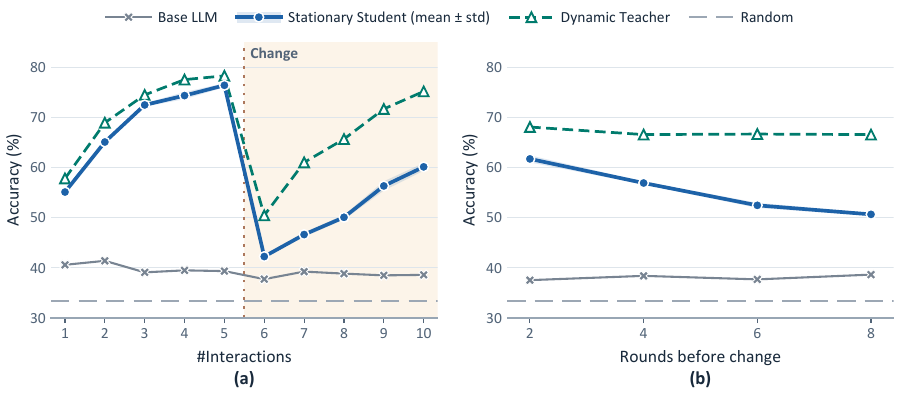}
    \caption{Flight-4D accuracy (a) around a change at round six and (b) after two new choices with different amounts of history before the change.}
    \label{fig:motivation}
\end{figure*}

We ask whether a longer history of earlier choices makes it
harder to infer a user's new preference after a change.
We construct two diagnostic datasets separately from the main
test set, each with 100 Flight-4D trajectories. The first has
a preference change at round six of ten. For each trajectory
in the second dataset, we keep the two observations after the change
fixed and prepend the last 2, 4, 6, or 8 rounds before the change.
We evaluate after the second new choice. We compare the
Qwen3.5-9B base model \citep{qwen2026qwen35}, its Stationary student averaged over
three training seeds, and the dynamic Bayesian teacher.

As evidence accumulates over the first five rounds, the
Stationary student's accuracy rises with each round
(Figure~\ref{fig:motivation}a). It drops sharply when the
preference changes at round six and recovers more slowly than
the dynamic teacher's accuracy as new evidence arrives.
The base model gains little from history, and its accuracy
varies little at the change. The dynamic teacher benefits
from accumulating evidence while preferences are stable
and adapts quickly when they change.

The drop in the student's accuracy alone cannot tell us
whether the student has too little evidence about the new
preference or whether evidence about the old preference
interferes with its decisions. After two new choices, the student's
accuracy declines as we retain more rounds before the change
(Figure~\ref{fig:motivation}b).
The base model and the dynamic teacher show little change
in accuracy as the length of the earlier history varies.

\section{Distilling Dynamic Bayesian Decisions}
\label{sec:method}

\subsection{Dynamic Bayesian Teacher}
\label{sec:teacher}

\paragraph{Likelihood model.}
Both Bayesian teachers use a softmax likelihood to update their beliefs
\citep{jeon2020reward}.
Given the utilities in Equation~\ref{eq:utility},
\begin{equation}
    p(o_t=k \mid z_t,X_t)
    =
    \frac{\exp(U(z_t,x_{t,k})/T)}
    {\sum_{j=1}^{3}\exp(U(z_t,x_{t,j})/T)},
    \label{eq:likelihood}
\end{equation}
where $T=0.1$. A binary likelihood assigns zero probability
to any hypothesis under which the chosen flight fails to
maximize utility. For the stationary teacher, no subsequent
evidence can then restore that hypothesis. The softmax
likelihood assigns every choice positive probability, so
even the stationary teacher can revise its beliefs as new
evidence arrives.

\paragraph{State transition.}
For $N=|\mathcal Z|$ states, the dynamic teacher assigns
probability $\rho$ to retaining the current state and
distributes the remaining mass uniformly over alternatives.
Its transition matrix is
\begin{equation}
    \mathbf{A}
    =
    \rho\mathbf{I}_N
    +(1-\rho)\frac{
    \mathbf{1}\mathbf{1}^{\top}-\mathbf{I}_N
    }{N-1},
\end{equation}
where $\mathbf{I}_N$ is the identity matrix and $\mathbf 1$
is the all-ones vector. We set $\rho=0.9$.

\paragraph{Belief updating.}
Let $b_t^-(z)$ and $b_t^+(z)$ denote the predictive and posterior
beliefs at round $t$, respectively. The initial prior is uniform.
After observing the user's choice $o_t$, the Bayesian teacher updates
its belief according to
\begin{equation}
    b_t^+(z)
    =
    \frac{b_t^-(z)p(o_t\mid z,X_t)}
    {\sum_{z'\in\mathcal{Z}}
    b_t^-(z')p(o_t\mid z',X_t)}.
\end{equation}
Marginalizing over possible transitions gives the predictive
belief for the next interaction,
\begin{equation}
    \mathbf{b}_{t+1}^-
    = \mathbf{A}^{\top}\mathbf{b}_t^+,
\end{equation}
where beliefs are column vectors. The stationary teacher instead
carries the posterior forward unchanged.

\paragraph{Recommendation.}
Before observing $o_t$, the teacher recommends the flight with
the highest expected utility under $b_t^-$,
\begin{equation}
    a_t^{\mathrm{T}}
    \in
    \arg\max_{k\in\{1,2,3\}}
    \sum_{z\in\mathcal{Z}}
    b_t^-(z)U(z,x_{t,k}).
\end{equation}
For evaluation after feedback, the teacher applies this rule using
$b_t^+$. Neither Bayesian teacher observes the true preference
or the timing of a preference change.

\subsection{Training Data and Supervision}
\label{sec:training}

To isolate the effect of supervision, we vary who supplies
the recommendations while keeping the menus and user choices fixed.
For each of the 624 initial preferences, we generate ten
15-round Flight-4D trajectories, giving 6,240 training trajectories.
With probability
$0.5$, a trajectory contains one preference change at a round
drawn uniformly from rounds 6--10. Otherwise the preference
remains fixed.

The \textbf{Stationary}
and \textbf{Dynamic} students receive recommendations from their
respective Bayesian teachers. The \textbf{Oracle} label is the
flight that maximizes utility under the true preference.
No student observes the preference state.

Let $y_{t,i}$ be token $i$ of the teacher's response for
$a_t^{\mathrm T}$ and $C_{t,i}$ its preceding context.
We minimize the full-vocabulary cross-entropy
\begin{equation}
 \mathcal L_{\mathrm{act}}(\theta)=
 -\mathbb E_{t,i}\big[\log p_\theta(y_{t,i}\mid C_{t,i})\big].
\end{equation}
We average over tokens in the teacher's recommendations across rounds.
Students receive no belief labels and
act independently at test time. We train each student with three independent training seeds. Settings appear in
Appendix~\ref{app:training}.

\section{Generalization to Changing Latent States}
\label{sec:generalization}

\begin{table*}[!t]
\centering
\begingroup
\centering
\fontsize{8.5}{10.2}\selectfont
\setlength{\tabcolsep}{1.2pt}
\renewcommand{\arraystretch}{1.09}
\newcommand{\scoredev}[1]{{\fontsize{6.8}{7}\selectfont$\pm#1$}}
\begin{tabular*}{\linewidth}{@{\extracolsep{\fill}}l*{8}{c}@{}}
\toprule
& \multicolumn{3}{c}{\textbf{Overall}}
& \multicolumn{2}{c}{\textbf{Flight + Hotel}}
& \multicolumn{3}{c}{\textbf{WebShop}}\\
\cmidrule(lr){2-4}\cmidrule(lr){5-6}\cmidrule(lr){7-9}
Method & Flight & Hotel & WebShop & 0 changes & $\geq 1$ change & 5 rounds & 15 rounds & 30 rounds\\
\midrule
\rowcolor[HTML]{EBF1F6}\multicolumn{9}{c}{\textbf{Qwen3.5-9B}}\\
Base LLM & 35.33 & 36.19 & 42.21 & 36.25 & 35.37 & 46.27 & 42.71 & 41.02\\
Oracle Student & 44.14\scoredev{0.26} & 44.28\scoredev{1.21} & 58.29\scoredev{0.32} & 55.16\scoredev{0.54} & 43.17\scoredev{0.36} & 62.77\scoredev{0.03} & 59.11\scoredev{0.28} & 56.86\scoredev{0.48}\\
Stationary Student & \underline{47.00}\scoredev{0.03} & \underline{48.22}\scoredev{0.47} & \underline{59.46}\scoredev{0.52} & \textbf{68.73}\scoredev{0.38} & \underline{45.22}\scoredev{0.07} & \textbf{65.23}\scoredev{0.62} & \underline{60.05}\scoredev{0.56} & \underline{57.83}\scoredev{0.53}\\
Dynamic Student & \textbf{57.73}\scoredev{0.20} & \textbf{56.71}\scoredev{0.26} & \textbf{61.13}\scoredev{0.55} & \underline{65.67}\scoredev{0.32} & \textbf{56.88}\scoredev{0.24} & \underline{64.08}\scoredev{0.58} & \textbf{61.88}\scoredev{0.68} & \textbf{60.11}\scoredev{0.49}\\
\midrule
\rowcolor[HTML]{EBF1F6}\multicolumn{9}{c}{\textbf{Llama-3.1-8B-Instruct}}\\
Base LLM & 35.45 & 37.29 & 45.32 & 36.90 & 35.57 & 52.63 & 46.60 & 43.04\\
Oracle Student & 43.11\scoredev{0.31} & 42.95\scoredev{0.53} & 58.71\scoredev{0.47} & 52.67\scoredev{0.49} & 42.24\scoredev{0.32} & \underline{62.41}\scoredev{0.48} & 59.76\scoredev{0.60} & 57.37\scoredev{0.44}\\
Stationary Student & \underline{47.26}\scoredev{0.30} & \underline{48.96}\scoredev{0.52} & \underline{59.01}\scoredev{0.08} & \textbf{65.94}\scoredev{0.07} & \underline{45.82}\scoredev{0.35} & \textbf{63.20}\scoredev{0.28} & \underline{60.06}\scoredev{0.29} & \underline{57.57}\scoredev{0.09}\\
Dynamic Student & \textbf{56.03}\scoredev{0.17} & \textbf{57.62}\scoredev{0.08} & \textbf{61.33}\scoredev{0.23} & \underline{62.71}\scoredev{0.07} & \textbf{55.65}\scoredev{0.16} & \underline{62.41}\scoredev{0.25} & \textbf{62.24}\scoredev{0.29} & \textbf{60.69}\scoredev{0.28}\\
\midrule
Dynamic Teacher & 63.56 & 66.74 & --- & 74.67 & 63.00 & --- & --- & ---\\
\bottomrule
\end{tabular*}
\endgroup

\caption{Accuracy (\%). Student scores show the mean $\pm$ sample SD over three training seeds. Base and teacher scores use one run.
Bold and underline mark the top two student means per backbone and column, including ties.
Flight + Hotel pools questions by change status across 15 and 30 rounds.
WebShop has 0, 2 and 5 changes at 5, 15 and 30 rounds, respectively.
Only Llama Base on WebShop uses additional queries (Appendix~\ref{app:shift-detail}).}
\label{tab:main}
\end{table*}

\subsection{Evaluation Protocol}
\label{sec:protocol}

We evaluate Qwen3.5-9B \citep{qwen2026qwen35} and
Llama-3.1-8B-Instruct \citep{grattafiori2024llama} on
Flight (2--8 attributes), Hotel (4 attributes), and WebShop
\citep{yao2022webshop}. We decode direct recommendations greedily throughout
(Appendix~\ref{app:protocol}). We pool held-out menus by group
and average student accuracy over three training seeds.

\paragraph{Flight and Hotel.}
We use ten trajectories per condition in each of eight tasks
(640 total). We allow 0 or 1 change in 15 rounds
(Section~\ref{sec:training}) and 0--5 in 30 rounds, sampling
30-round change points uniformly without replacement with at
least three rounds per preference. Flight-4D excludes ordered
training transitions. Without changes, we score rounds
1, 8, 15 or 1, 15, 30, respectively. Otherwise, we score the
final round and $t_c-1$ through $t_c+2$ for each change,
where $t_c$ is the first round under the new preference.
Overall accuracy counts each evaluated round once per trajectory.
Recovery curves count shared rounds separately for each change.

\paragraph{WebShop.}
In each of 99 categories, we join 1, 3, or 6 five-round
histories \citep{qiu2026teaching} to model one user changing
goals at segment boundaries (990 histories, 297 trajectories).
We score all five rounds or use the change rule above for
longer trajectories. We omit the Bayesian teacher because
we lack a model of product preferences.

\begin{figure*}[!t]
\centering
\includegraphics[width=.96\textwidth]{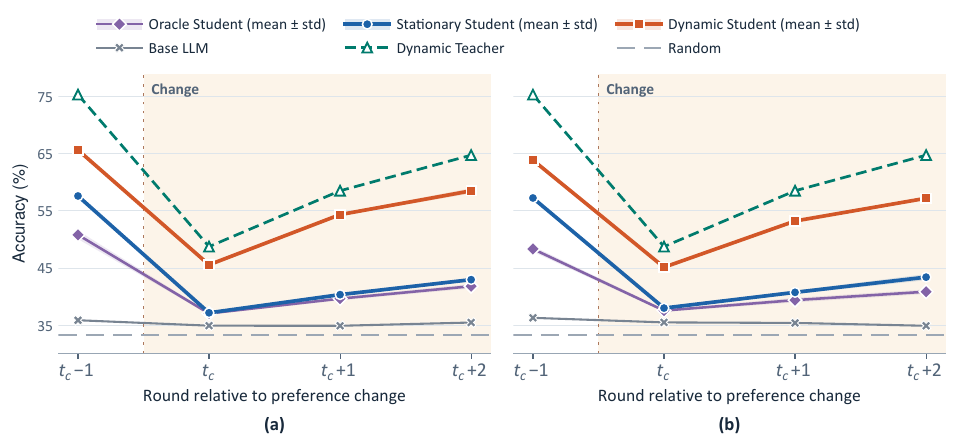}
\caption{Flight and Hotel accuracy for (a) Qwen3.5-9B and (b) Llama-3.1-8B-Instruct. The vertical dashed line marks the change between $t_c-1$ and $t_c$.}
\label{fig:recovery}
\end{figure*}

\subsection{Generalization Across Tasks}

Both Bayesian students outperform Oracle and the base model
overall in each domain (Table~\ref{tab:main}). Stationary has a
small advantage on Flight and Hotel without changes, but
Dynamic's larger lead on trajectories with changes gives it higher overall
accuracy in both domains. This pattern extends to WebShop,
where Stationary leads on five-round trajectories and Dynamic
on the longer trajectories with multiple changes.

\subsection{Inference Around a Preference Change}

On both backbones, Dynamic leads Stationary on average just
before a change (Figure~\ref{fig:recovery}). Both lose accuracy
at $t_c$, but Dynamic recovers more by $t_c+2$ on all eight
tasks. Oracle also recovers as new feedback arrives, while
base model accuracy changes little.
Appendix~\ref{app:shift-detail} reports results by flight dimension and change order, with a category-level analysis of WebShop.

\section{How Do Models Weigh Evidence?}
\label{sec:evidence}

We ask how different students weigh conflicting evidence
depending on its strength and when it appears in the interaction.


\subsection{Sensitivity to Evidence Strength}

We examine how students respond to conflicting evidence
about user preferences at varying strengths.

\begin{figure*}[!t]
\centering
\includegraphics[width=\textwidth]{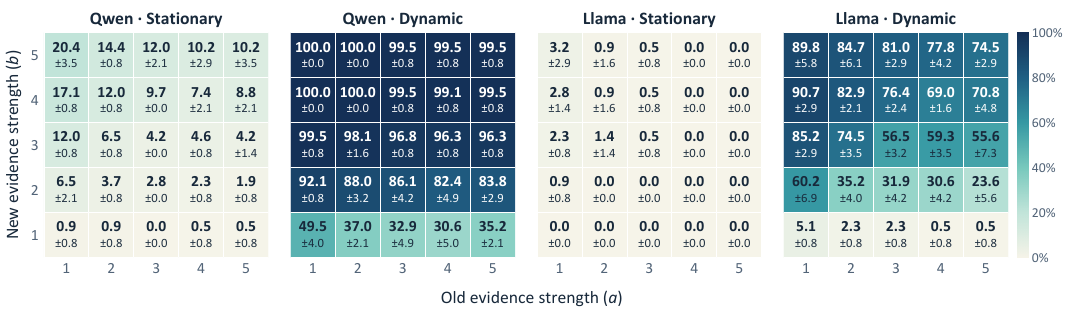}
\caption{Final-round match rate (\%, mean $\pm$ sample SD over three training seeds) by earlier ($a$) and new ($b$) evidence strength.}
\label{fig:heat}
\end{figure*}

\paragraph{Experimental setup.}
We construct 1,800 six-round Flight-4D trajectories.
Within each menu, flights differ only in price, departure time,
or duration. We vary the spacing $g\in\{1,\ldots,5\}$ of
the three normalized values $0.5-0.1g$, $0.5$, and $0.5+0.1g$.
Wider gaps make the same choice more informative
(Appendix~\ref{app:evidence}). Students see the flights
and feedback without strength labels.

Evidence favors low or high values. The user chooses the
lowest value for five rounds ($g=a$) and the highest in round
six ($g=b$), or vice versa. For all 25 pairs, we measure how
often the student matches this last direction on a held-out
menu ($g=3$), averaging equally across attributes.

\paragraph{Effects of earlier and recent evidence.}
Both Dynamic students follow the sixth choice more often than
Stationary (Figure~\ref{fig:heat}). Their match rates generally rise with
$b$ and fall with $a$. They also rise along the
diagonal, where $a=b$, so absolute strength matters even at a
fixed ratio. Dynamic Qwen responds more strongly than Dynamic
Llama to weak new evidence.

\subsection{Does a Sliding Window Explain the Student's Decisions?}

In Figure~\ref{fig:heat}, the first five rounds all have
strength $a$, so the last two rounds alone reveal both $a$
and $b$. We therefore test whether a Bayesian assistant using
only the last $k$ observations can reproduce the Dynamic
student's decisions.

\begin{figure*}[!t]
\centering
\includegraphics[width=.49\textwidth]{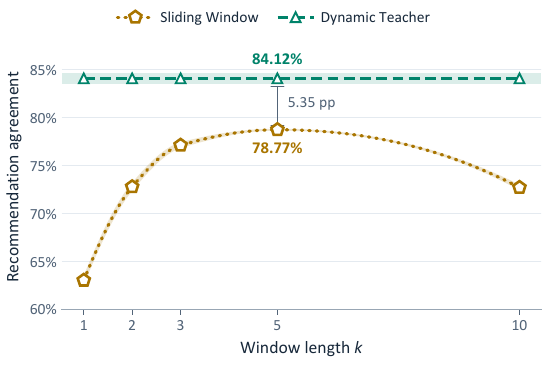}\hfill
\includegraphics[width=.49\textwidth]{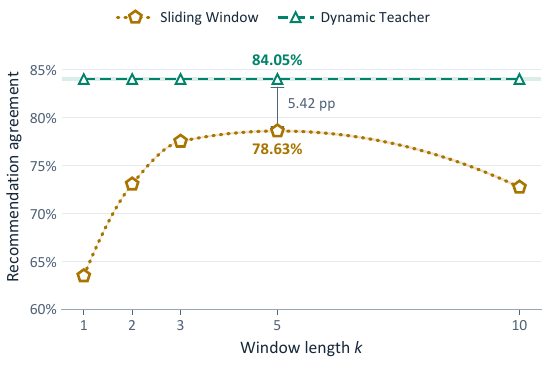}
\caption{Agreement with the Dynamic student on Qwen (left)
and Llama (right). Markers show five window lengths, the horizontal line shows agreement with the dynamic teacher, and shading gives $\pm1$ SD across training seeds.}
\label{fig:window}
\end{figure*}

\paragraph{Experimental setup.}
We reuse the Dynamic student's Flight-4D results from the main
evaluation for all three training seeds (Section~\ref{sec:protocol}).
We give the Bayesian assistants the same interaction histories
and held-out menus as the student. At each evaluation point $t$,
each sliding-window assistant starts from a uniform prior
and applies the stationary Bayesian update to the last
$\min(k,t)$ observations, with $k\in\{1,2,3,5,10\}$.
The dynamic teacher updates its beliefs throughout the
interaction, weighing both earlier and recent evidence.
Each assistant maximizes expected utility. We measure agreement
with the student as the fraction of held-out menus on which
both recommend the same flight.

\paragraph{Agreement.}
On both backbones, the Dynamic student agrees more often
with its teacher than with the best sliding window
($k=5$, Figure~\ref{fig:window}). This suggests that the
student still weighs earlier evidence instead of simply
discarding it after a fixed number of rounds.

\section{How Do LLMs Represent and Use Beliefs?}
\label{sec:posterior}

We examine how students report their beliefs, what information
about the dynamic teacher's posterior their internal representations
encode, and how these representations influence their decisions.


\subsection{Explicit Belief Supervision}
\label{sec:explicit}

Does explicit belief supervision (BS) improve both the
beliefs students report and the decisions they make?

\paragraph{Experimental setup.}
All experiments in Section~\ref{sec:posterior} use Qwen3.5-9B.
We train a Dynamic student with BS on the same Flight-4D
trajectories and three training seeds as the action-only
Dynamic student. We evaluate both students on the same
teacher-generated histories at the rounds used in the main
Flight-4D evaluation (80 trajectories).

\begin{figure}[!t]
\centering
\includegraphics[width=\linewidth]{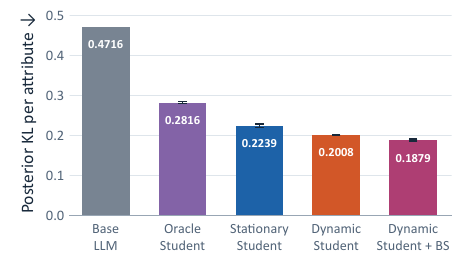}
\caption{Test KL per attribute at the layer selected on validation data (lower is better). Error bars show $\pm1$ sample SD over three student training seeds.}
\label{fig:probe}
\end{figure}

\begin{figure*}[!t]
\centering
\includegraphics[width=\textwidth]{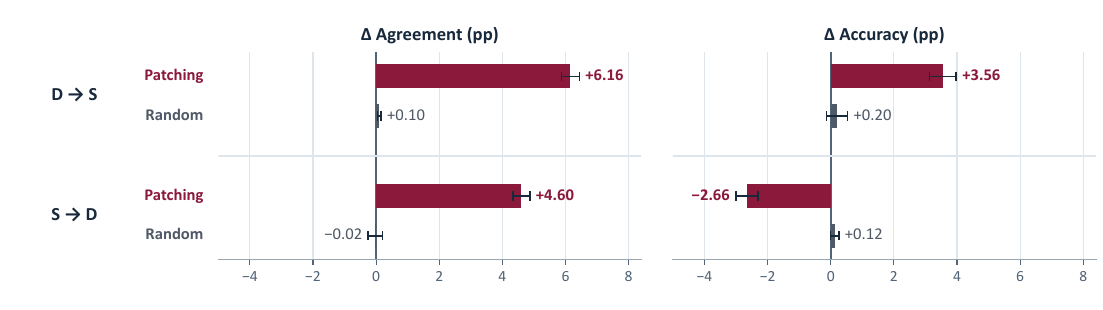}
\caption{Patching changes donor agreement and recipient accuracy.
Arrows run from donor to recipient (D for Dynamic, S for Stationary).
Error bars show $\pm1$ sample SD of paired differences across three training seeds.}
\label{fig:patch}
\end{figure*}

\paragraph{Belief supervision.}
Before recommending a flight, the dynamic teacher assigns
probability $p_{t,d}(g)$ to weight $v_g$ on attribute $d$
under its predictive belief $b_t^-$,
\begin{equation}
 p_{t,d}(g)=\sum_{z:\,z_d=v_g} b_t^-(z).
 \label{eq:target}
\end{equation}
The student predicts grades for departure time, duration,
stops, and price in that order. At each step, it applies
softmax to the five grade logits to obtain $q_{t,d}$ and
appends the most likely grade to the belief prefix.
It then recommends a flight. We add the mean KL divergence
over rounds and attributes to the action loss,
\begin{equation}
\begin{aligned}
 \mathcal L_{\mathrm{joint}} &=
 \mathcal L_{\mathrm{act}}+\lambda\mathcal L_{\mathrm{belief}},\\
 \mathcal L_{\mathrm{belief}} &=
 \mathbb E_{t,d}\!\left[
 D_{\mathrm{KL}}(p_{t,d}\,\|\,q_{t,d})\right].
\end{aligned}
\label{eq:joint}
\end{equation}

\begin{table}[!ht]
\centering
\fontsize{10}{11.5}\selectfont
\setlength{\tabcolsep}{3pt}
\begin{tabular}{@{}lccc@{}}
\toprule
Supervision & \shortstack{Prompt\\KL $\downarrow$}
& \shortstack{Direct\\Acc. $\uparrow$} & \shortstack{Prompt\\Acc. $\uparrow$}\\
\midrule
Action Only & 0.3912 & \textbf{62.30} & 59.91\\
Action + BS & \textbf{0.1728} & 61.48 & \textbf{61.74}\\
\bottomrule
\end{tabular}
\caption{Flight-4D with and without BS. Prompt KL measures divergence from the teacher in nats per attribute. Accuracy (\%) compares direct choices with an external rule using reported marginals (Prompt).}
\label{tab:explicit}
\end{table}

After feedback, \emph{Direct} requests a recommendation
without a belief prefix. In \emph{Prompt}, we ask four
independent questions, one per attribute, on the same
history before showing a new menu. We compare the reported
marginals with those of $b_t^+$. An external decision rule
follows the teacher's procedure to compute each flight's
expected utility from the reported marginals and choose
the maximizer (Section~\ref{sec:teacher}, Appendix~\ref{app:belief}).

\paragraph{Beliefs and decisions.}
BS improves the reported marginals and the external rule's
accuracy (Table~\ref{tab:explicit}). On average, the external rule slightly
outperforms the BS student's own recommendations. The
action-only student shows the reverse pattern and makes the
most accurate direct recommendations.

\subsection{Probing Posterior Beliefs}

How does supervision shape students' internal representations
of changing preferences? We use linear probes to test how
accurately the dynamic Bayesian teacher's posterior marginals can be
decoded from these representations.

\paragraph{Experimental setup.}
We generate 500 training and 100 validation trajectories under the 15-round Flight-4D protocol (Section~\ref{sec:training}). All models see identical prefixes on the main Flight-4D test set. For the frozen base model and all four students, we probe each layer at the final feedback token to decode the four marginals of $b_t^+$. We select the layer minimizing validation KL with one probe seed and average test KL across all rounds and three probe seeds (Appendix~\ref{app:probes}).

\paragraph{Posterior decoding.}
Probes recover the dynamic teacher's posterior marginals
more accurately from Stationary than from Oracle, and more
accurately still from Dynamic (Figure~\ref{fig:probe}).
Even without explicit belief supervision, imitating the
dynamic teacher's decisions thus makes its beliefs more
accessible to a linear probe. BS further improves decoding,
although it does not improve direct recommendation accuracy
(Table~\ref{tab:explicit}).

\subsection{Intervening on Internal Representations}

Decoding a belief does not show that a model uses it
\citep{elazar2021amnesic}. We test whether transferring
activations between Dynamic and Stationary at layers
encoding posterior marginals changes
recommendations \citep{geiger2021causal,zhang2024patching}.

\paragraph{Experimental setup.}
We intervene in
rounds six through eight of 50 trajectories from the first
diagnostic dataset in Section~\ref{sec:motivation}.
We replace the recipient's activation vectors with the donor's
at the corresponding layers and token positions. As a control,
we perturb each vector by the same amount in a random direction
(Appendix~\ref{app:patch}).

\paragraph{Direction of transfer.}
In both directions, activation patching increases agreement
with the donor substantially more than random perturbations
do (Figure~\ref{fig:patch}). Transferring Dynamic activations
to the Stationary student improves the Stationary student's
accuracy. Transferring Stationary activations to the Dynamic
student lowers the Dynamic student's accuracy.

\section{Conclusion}

Language models can learn to infer changing latent states
by imitating a dynamic Bayesian teacher's decisions.
This ability generalizes to longer interactions and new
tasks, including settings where explicit Bayesian modeling
is difficult. When observations conflict, students
weigh evidence according to its strength and timing.
Their internal representations encode information about the
teacher's posterior, and transferring activations
between students moves the recipient's decisions toward
the donor's.
These findings extend the demonstrated scope of Bayesian
reasoning in LLMs from accumulating evidence about a fixed
latent state to tracking a state that changes over time.

\section*{Limitations}

Due to computational constraints, we limit our experiments
to 8B and 9B models. It remains open whether our findings
generalize to larger language models. Our controlled
experiments also focus on discrete latent states. Future
work could extend this investigation to continuous latent
spaces and a broader range of real-world applications
beyond recommendation.

\bibliography{belief}

\clearpage
\appendix
\section{Training Configuration}
\label{app:training}

We fine-tune Qwen3.5-9B and Llama-3.1-8B-Instruct on Flight-4D
with a separate LoRA adapter \citep{hu2022lora} for each
supervision type and training seed (10, 20, 42). On Qwen, Action and
Action + BS share the settings in Table~\ref{tab:training},
with $\lambda=1$ for the added belief loss in Action + BS.

\par\medskip\begingroup\captionsetup{hypcap=false}
\centering\fontsize{10}{11.5}\selectfont
\setlength{\tabcolsep}{3pt}
\begin{tabular*}{\linewidth}{@{\extracolsep{\fill}}lr@{}}
\toprule
Hyperparameter & Value\\
\midrule
Batch size & 16\\
Epochs & 1\\
Optimizer & AdamW\\
Peak learning rate & $2\times10^{-5}$\\
Schedule & Cosine\\
Warmup ratio & 3\%\\
LoRA rank & 16\\
LoRA $\alpha$ & 32\\
LoRA dropout & 0.05\\
\bottomrule
\end{tabular*}
\captionof{table}{Shared training settings.}
\label{tab:training}
\endgroup

\section{Evaluation Details}
\label{app:protocol}

\paragraph{Recommendation generation.}
For direct recommendations, we initially allow up to 64 tokens
and decode over the full vocabulary. We use temperature
zero in vLLM and disable sampling in Transformers.
The temperature
$T=0.1$ in Equation~\ref{eq:likelihood} controls how the
Bayesian teachers interpret user choices.

\paragraph{Flight-4D normalization.}
We use the Flight-4D attribute grids from the data released by
\citet{qiu2026teaching} to construct the flights shown to users.
Departure times range from 06:00 to 22:00 in 96-minute steps,
durations from 30 to 1,200 minutes in 117-minute steps, and
prices from \$100 to \$1,000 in \$90 steps. Flights have zero,
one, or two stops. For utility calculations, we normalize
each value $v$ to $(v-v_{\min})/(v_{\max}-v_{\min})$ using
the endpoints of its attribute grid.

\paragraph{Overlapping evaluation points.}
Suppose preferences change at $t_1=6$ and $t_2=9$.
Each preference lasts at least three rounds, so round 8
still falls under the preference introduced in round 6.
Since $8=t_1+2=t_2-1$, the recovery curves count this
round twice, once at offset $+2$ for the first change and
once at offset $-1$ for the second.
If preferences change in round 28 of a 30-round trajectory,
round 30 is both the final round and $t_c+2$. We count it once
in overall accuracy and at offset $+2$ in the recovery curve.

\paragraph{WebShop inputs.}
The assistant sees product titles and specifications.
Each five-round segment retains its original goal and held-out menus.

\section{How History Before a Change Affects the Dynamic Student}
\label{app:e0}
\begin{figure*}[!tp]
\centering
\includegraphics[width=\textwidth]{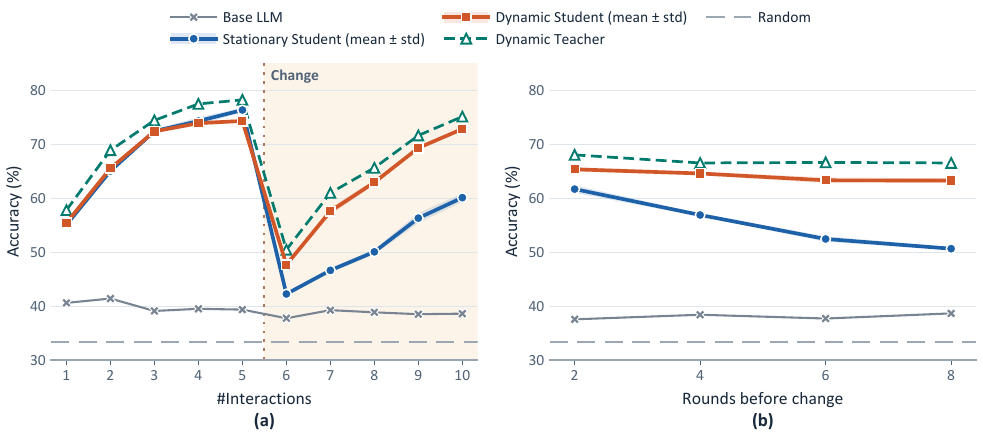}
\caption{Flight-4D accuracy (a) around a change at round six and
(b) after two new choices as history before the change varies. Student curves
show means and bands show one standard deviation across three training seeds.}
\label{fig:e0-dynamic}
\end{figure*}

We evaluate the Dynamic student on both Flight-4D datasets from
Section~\ref{sec:motivation} (100 trajectories each).
Before the change, both students become more accurate as
evidence accumulates. Their accuracy is similar at first,
but Stationary becomes slightly more accurate at identifying
the best flight under the original preference. Dynamic
recovers faster after the change (Figure~\ref{fig:e0-dynamic}a).
After two new choices, retaining more rounds before the change reduces
accuracy much less for Dynamic than for Stationary
(Figure~\ref{fig:e0-dynamic}b).

\par

\section{Generalization Across Tasks and Preference Changes}
\label{app:shift-detail}
We use the main test set (Section~\ref{sec:protocol}). Student curves show the mean and bands show one standard deviation across three training seeds.

\begin{figure*}[!tp]
\centering
\includegraphics[width=\textwidth]{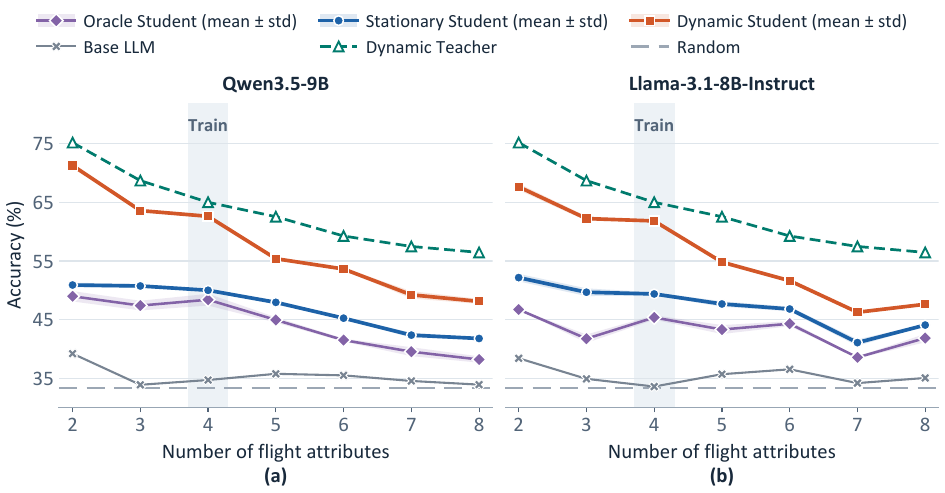}
\caption{Flight accuracy by attribute count. Shading marks the training dimension.}
\label{fig:flight-dimensions}
\end{figure*}

\paragraph{Number of flight attributes.}
We pool all evaluation points within each Flight task. Dynamic leads the students on both backbones for all seven tasks (Figure~\ref{fig:flight-dimensions}).

Accuracy generally declines as the number of flight attributes
increases and students must infer more preference weights.

\begin{figure*}[!tp]
\centering
\includegraphics[width=\textwidth]{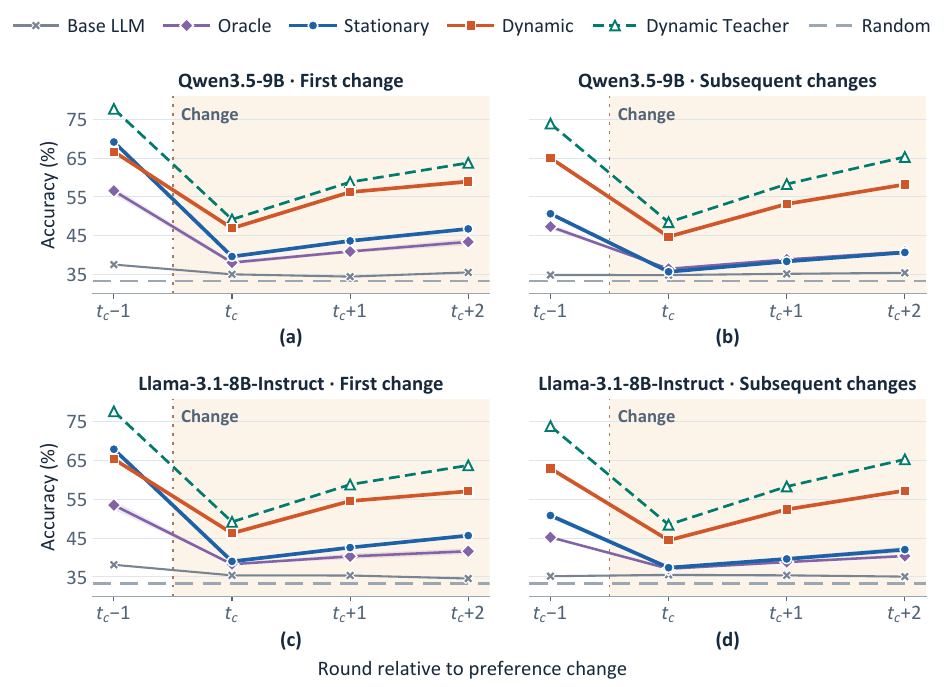}
\caption{Flight and Hotel accuracy around the first preference change (left) and subsequent changes (right)
for Qwen3.5-9B (top) and Llama-3.1-8B-Instruct (bottom).
Student curves show the mean across three training seeds, with bands spanning $\pm$ one standard deviation.}
\label{fig:flight-hotel-split}
\end{figure*}

\paragraph{First and subsequent changes in Flight and Hotel.}
At $t_c-1$, the last round before a change, the new preference
has yet to take effect. We analyze first and later changes
separately to distinguish histories with and without conflicting
evidence (Figure~\ref{fig:flight-hotel-split}). Before the first change, every choice reflects the
original preference. Stationary can accumulate this
evidence without interference from earlier preferences and
is more accurate at $t_c-1$. Dynamic overtakes it after the
first choice under the new preference.
Before later changes, the history already spans multiple
preferences, and Dynamic leads at $t_c-1$.

\paragraph{Final-round performance.}
We count each trajectory once, at its final round. On both backbones,
Stationary is the most accurate student when preferences stay fixed.
After one or more changes, Dynamic leads at the final round (Table~\ref{tab:final-round}).

\begin{table*}[!tp]
\centering
\begingroup
\centering
\fontsize{10}{11.5}\selectfont
\setlength{\tabcolsep}{2pt}
\renewcommand{\arraystretch}{1.09}
\newcommand{\scoredev}[1]{{$\pm#1$}}
\begin{tabular*}{\linewidth}{@{\extracolsep{\fill}}l*{5}{c}@{}}
\toprule
& \multicolumn{2}{c}{\textbf{15 rounds}} & \multicolumn{3}{c}{\textbf{30 rounds}}\\
\cmidrule(lr){2-3}\cmidrule(lr){4-6}
Method & 0 changes & 1 change & 0 changes & 1 change & 2--5 changes\\
\midrule
\rowcolor[HTML]{EBF1F6}\multicolumn{6}{c}{\textbf{Qwen3.5-9B}}\\
Base LLM & 34.62 & 33.19 & 38.19 & 39.06 & 36.31\\
Oracle Student & 59.54\scoredev{1.71} & 53.54\scoredev{0.74} & 67.96\scoredev{1.22} & 58.67\scoredev{0.89} & \underline{47.26}\scoredev{0.34}\\
Stationary Student & \textbf{75.54}\scoredev{0.40} & \underline{59.96}\scoredev{0.91} & \textbf{79.42}\scoredev{1.06} & \underline{60.17}\scoredev{0.43} & 45.94\scoredev{0.57}\\
Dynamic Student & \underline{70.98}\scoredev{0.53} & \textbf{68.92}\scoredev{0.34} & \underline{73.94}\scoredev{0.92} & \textbf{69.75}\scoredev{0.17} & \textbf{64.66}\scoredev{0.22}\\
\midrule
\rowcolor[HTML]{EBF1F6}\multicolumn{6}{c}{\textbf{Llama-3.1-8B-Instruct}}\\
Base LLM & 36.25 & 32.75 & 38.88 & 37.44 & 36.25\\
Oracle Student & 55.23\scoredev{0.51} & 50.67\scoredev{0.13} & 62.79\scoredev{0.24} & 56.65\scoredev{1.31} & 45.93\scoredev{0.64}\\
Stationary Student & \textbf{72.96}\scoredev{0.59} & \underline{58.62}\scoredev{0.51} & \textbf{75.35}\scoredev{0.98} & \underline{63.38}\scoredev{0.70} & \underline{49.89}\scoredev{0.61}\\
Dynamic Student & \underline{67.52}\scoredev{0.42} & \textbf{66.65}\scoredev{0.16} & \underline{68.12}\scoredev{0.38} & \textbf{67.19}\scoredev{0.49} & \textbf{62.29}\scoredev{0.41}\\
\midrule
Dynamic Teacher & 83.38 & 78.62 & 88.56 & 78.94 & 73.98\\
\bottomrule
\end{tabular*}
\endgroup
\par
\caption{Final-round accuracy (\%) on Flight and Hotel. Student scores show the mean $\pm$ sample SD across three training seeds. Base and teacher scores use one run. Bold and underline mark the best and second-best student means per backbone and column.}
\label{tab:final-round}
\end{table*}

\begin{figure*}[!tp]
\centering
\includegraphics[width=\textwidth]{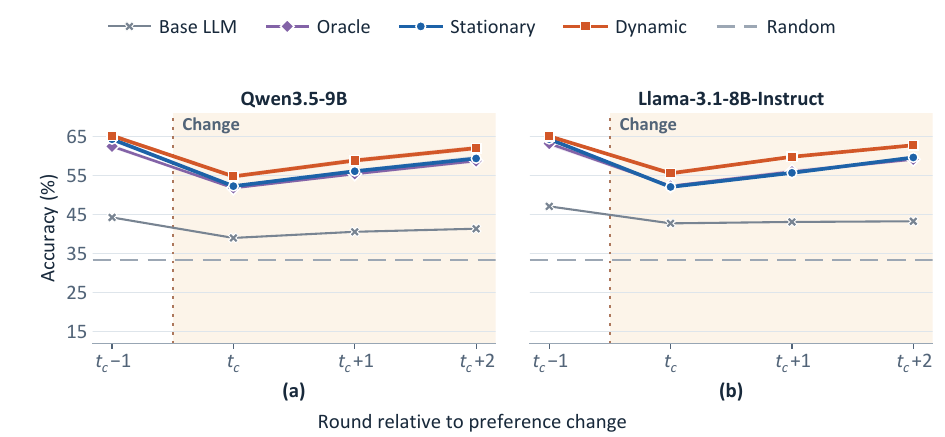}
\caption{WebShop accuracy across all changes for (a) Qwen3.5-9B and (b) Llama-3.1-8B-Instruct.}
\label{fig:web-recovery}
\end{figure*}

\begin{figure*}[!tp]
\centering
\includegraphics[width=\textwidth]{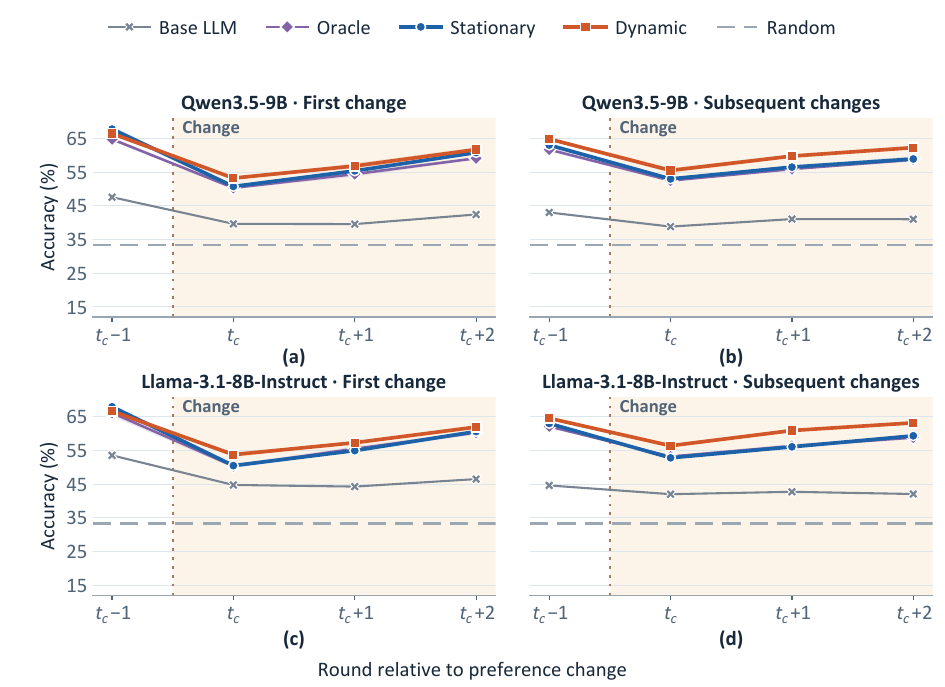}
\caption{WebShop accuracy around the first change (left) and subsequent changes (right).}
\label{fig:web-split}
\end{figure*}

\paragraph{WebShop.}
For the Llama base model only (Table~\ref{tab:main} and
Figures~\ref{fig:web-recovery} and~\ref{fig:web-split}), we also
extract implied choices. If needed, we continue truncated responses
up to 1,024 tokens in total and ask one separate follow-up question
if the choice remains unclear. We keep the original history fixed.

Both Bayesian students regain accuracy as they observe more
choices under the new shopping goal
(Figure~\ref{fig:web-recovery}).
Separating changes reveals when their predictions differ most
(Figure~\ref{fig:web-split}). Stationary nearly catches up with Dynamic
by $t_c+2$ after the first change. A larger gap remains after subsequent changes
on both backbones.

\paragraph{Significance of the WebShop results.}
Dynamic's modest advantage on WebShop may reflect the
difficulty of interpreting product titles and specifications
after training on structured flight attributes.
We compute paired accuracy differences within each of the 99 WebShop
categories and average across three training seeds. We resample the 99 categories with replacement 10,000 times,
using the same draws for all models. Each sampled category
contributes all three trajectories and all their evaluated rounds.

\begin{figure*}[!tp]
\centering
\includegraphics[width=\textwidth]{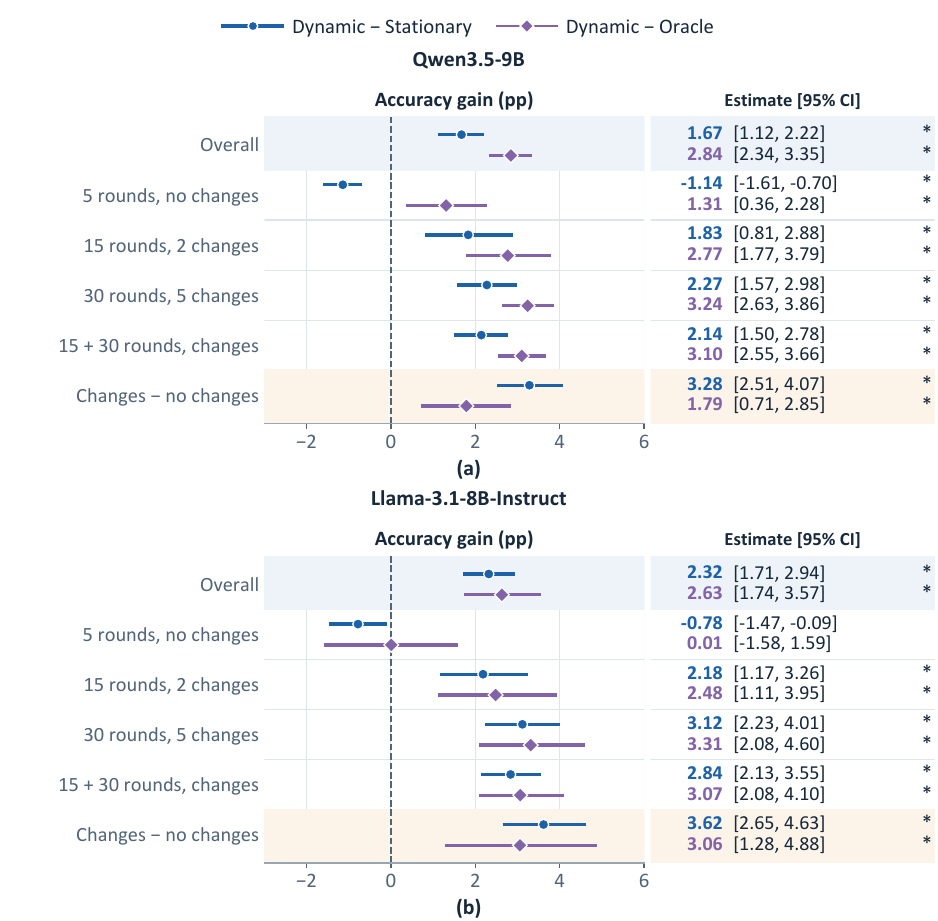}\par\nobreak
{\centering\small $\ast$~$p<0.05$ after Holm correction.\par\nobreak}
\caption{Dynamic's accuracy gain (percentage points) with pointwise 95\% percentile intervals.
Holm correction covers all 24 two-sided centered bootstrap tests. The last row compares the pooled gain with changes to the gain without changes.}
\label{fig:web-bootstrap}
\end{figure*}
On both backbones, Dynamic's overall accuracy exceeds that
of both Stationary and Oracle after Holm correction
(adjusted $p=0.0024$ for all four comparisons).
Dynamic's advantage over Stationary is larger on trajectories with
changes on both backbones (Figure~\ref{fig:web-bootstrap}). On trajectories
without changes, Stationary's lead survives correction only on Qwen.

\section{Evidence Strength and Controlled Histories}
\label{app:evidence}

\paragraph{Why spacing controls evidence strength.}
Let $w$ be the weight on the varying attribute and $C$
the combined utility of the other attributes, which are
identical across the three flights. The highest and lowest
values give utilities $U_H=C+w(0.5+0.1g)$ and
$U_L=C+w(0.5-0.1g)$. Let $p_H$ and $p_L$ denote the
corresponding choice probabilities under the same preference
hypothesis. The common denominator in
Equation~\ref{eq:likelihood} cancels, giving
\[
\begin{aligned}
\log\frac{p_H}{p_L}
 &= \log\frac{\exp(U_H/T)}{\exp(U_L/T)}\\
 &= \frac{U_H-U_L}{T} = \frac{0.2gw}{T}.
\end{aligned}
\]
By symmetry, $p_L(w)=p_H(-w)$. Thus, for $w>0$,
a choice of the highest value favors $w$ over $-w$ by a
likelihood ratio of $\exp(0.2gw/T)$, which grows with $g$.
Choosing the lowest value favors $-w$ by the same factor. For example, prices of
\$370, \$550, and \$730 correspond to $0.3$, $0.5$, and
$0.7$ ($g=2$). With $w=-0.5$ and $T=0.1$, the log ratio
is $-2$, so the cheapest flight is $e^2\approx7.4$ times
as likely to be chosen as the most expensive one.

\paragraph{Controlled histories.}
Stops have only three levels and cannot support five spacings. For each of the other three attributes, we pair five values of $a$
with five values of $b$. For each pair, we cross the low-to-high and high-to-low choice patterns with all six orders of the three flights
in the held-out question and draw two random backgrounds per
combination. This gives $2\times6\times2=24$ histories per
attribute and strength pair, for a total of
$3\times5\times5\times24=1{,}800$ trajectories.

For the Bayesian teacher, choosing the highest value
provides evidence for a positive weight and choosing the
lowest provides evidence for a negative weight. The sixth
choice thus provides evidence in the opposite direction
to the first five. In each of the six rounds,
we draw one value uniformly from the grid of each remaining
attribute and share these values across the three flights.
We shuffle the flights and draw the assistant's recommendation
uniformly from the three positions. The user's choice follows
the prescribed direction. For the held-out menu, we draw a
combination of the remaining attributes that differs from
all six earlier combinations and use the assigned flight order.
We reuse each background, including the option orders and
recommendation positions, across all 25 strength pairs.
Every student sees the same histories.

\section{Explicit Belief Supervision Details}
\label{app:belief}

\paragraph{Training.}
The dynamic teacher uses the same $b_t^-$ for its recommendation
and the targets in Equation~\ref{eq:target}. Grade $g$ indexes
the $g$-th weight $v_g$ in $(-1,-0.5,0,0.5,1)$.
The student estimates the four attributes in order, starting
with departure time, followed by duration, stops, and price.
Let $\ell_{t,d,g}$ be its logit for the token representing
grade $g$, given the preceding dialogue, the current menu,
and the estimates already written in this round. We normalize these five logits to obtain
\begin{equation}
 q_{t,d}(g)=\frac{\exp\ell_{t,d,g}}
 {\sum_{j=1}^{5}\exp\ell_{t,d,j}}.
 \label{eq:readout}
\end{equation}
For each attribute, we insert the student's most probable
grade $\hat g_{t,d}=\arg\max_g q_{t,d}(g)$ into the belief prefix
that precedes the recommendation.
We set $\lambda=1$ in Equation~\ref{eq:joint}.
The action loss averages cross-entropy over the full recommendation response.

\paragraph{Evaluation.}
We keep the interaction histories fixed and never append the student's
belief estimates. Both students recommend flights directly
without a belief prefix. To evaluate their reports separately,
we ask four independent questions, one per attribute, before
showing any new menu. Each question uses the same history
through the user's feedback in round $t$.
We normalize the five grade scores as in
Equation~\ref{eq:readout} to obtain $\tilde q_{t,d}$.
Prompt KL compares $\tilde q_{t,d}$ with the corresponding
marginal of the teacher's posterior $b_t^+$ after the teacher
observes the user's choice $o_t$. An external decision rule
uses the reported marginals to
compute the expected weights $\bar z$ and select the flight
$\tilde x_k$ with the highest expected utility,
\begin{equation}
 \bar z_d=\sum_g v_g\tilde q_{t,d}(g),\quad
 \hat a\in\arg\max_k \bar z^\top\phi(\tilde x_k).
 \label{eq:external}
\end{equation}
We score the student's direct recommendations and the external
rule's decisions on the same held-out menus.

\section{Probe Training and Aggregation}
\label{app:probes}

All models receive identical prefixes of the Flight dialogue.
Table~\ref{tab:prompt-action} in Appendix~\ref{app:prompts} marks the token we probe at the end
of the user's feedback. With the model frozen, we extract the
internal representation at this token from each of the 32 Transformer
blocks before final normalization. We standardize features using training
means and standard deviations, flooring the latter at $10^{-6}$.
Each layer has a separate linear probe with 20 outputs.
A softmax over the five grades for each attribute gives
four marginal distributions. We minimize the KL divergence
from the dynamic teacher to the probe, summed over the
five grades and averaged over attributes and examples.

\begin{table}[!ht]
\centering\fontsize{10}{11.5}\selectfont
\begin{tabular*}{\linewidth}{@{\extracolsep{\fill}}lr@{}}
\toprule
Hyperparameter & Value\\
\midrule
Optimizer & AdamW\\
Learning rate & $10^{-3}$\\
Weight decay & 0.01\\
Batch size & 128\\
Maximum epochs & 30\\
Early stopping patience & 5\\
Precision & FP32\\
Probe training seeds & 0, 1, 2\\
\bottomrule
\end{tabular*}
\caption{Linear probe training.}
\label{tab:probe-training}
\end{table}

\paragraph{Layer selection.}
We select a layer separately for the base model and for each
student training seed of each variant. With probe training
seed 0, we train a probe at every layer and retain the epoch
with the lowest validation KL. We choose the layer with the
lowest such score. We then train two more probes at that layer with
probe training seeds 1 and 2.

\paragraph{Test scores.}
We average test KL over the four attributes
and all test rounds. For Figure~\ref{fig:probe}, we average
the scores across three probe training seeds for each model,
then across three student training seeds for each student variant.

\paragraph{Shuffled trajectory control.}
To test how much the probes rely on the correspondence between
an interaction and the teacher's posterior, we shuffle the
training targets across trajectories \citep{hewitt2019control}.
Each of the 500 training trajectories receives the posterior
sequence of a different trajectory, with all 15 rounds in
their original order. We leave validation and test data unchanged.
For each model checkpoint, we compare the matched and shuffled probes
at the layer selected with matched targets, using probe training
seed 0 for both.

\begin{table*}[!t]
\centering\fontsize{10}{11.5}\selectfont
\setlength{\tabcolsep}{3pt}
\renewcommand{\arraystretch}{1.24}
\begin{tabular*}{\textwidth}{@{\extracolsep{\fill}}l*{9}{c}@{}}
\toprule
& \multicolumn{3}{c}{\textbf{Selected layer}} &
\multicolumn{3}{c}{\textbf{Matched KL}} &
\multicolumn{3}{c}{\textbf{Shuffled KL}}\\
\cmidrule(lr){2-4}\cmidrule(lr){5-7}\cmidrule(lr){8-10}
Model & 10 & 20 & 42 & 10 & 20 & 42 & 10 & 20 & 42\\
\midrule
Oracle & 20 & 19 & 20 & 0.2795 & 0.2813 & 0.2867 & 0.5286 & 0.5319 & 0.5329\\
Stationary & 19 & 19 & 20 & 0.2300 & 0.2189 & 0.2236 & 0.5357 & 0.5408 & 0.5360\\
Dynamic & 19 & 19 & 19 & 0.1976 & 0.2016 & 0.1983 & 0.5426 & 0.5489 & 0.5359\\
Dynamic + BS & 21 & 20 & 21 & 0.1868 & 0.1870 & 0.1919 & 0.5275 & 0.5270 & 0.5276\\
\midrule
Base model & \multicolumn{3}{c}{21} & \multicolumn{3}{c}{0.4739} & \multicolumn{3}{c}{0.5387}\\
\bottomrule
\end{tabular*}
\caption{Test KL per attribute with matched and shuffled training targets.
Columns 10, 20, and 42 denote student training seeds. The base model has no training seed.
Each pair uses the same layer and probe training seed 0.}
\label{tab:shuffle}
\end{table*}

For every model checkpoint, shuffling raises test KL above the
uniform baseline of 0.4778 (Table~\ref{tab:shuffle}).
Preserving round order alone is insufficient to recover
the teacher's posterior.

\begin{figure*}[!p]
\centering
\includegraphics[width=\textwidth]{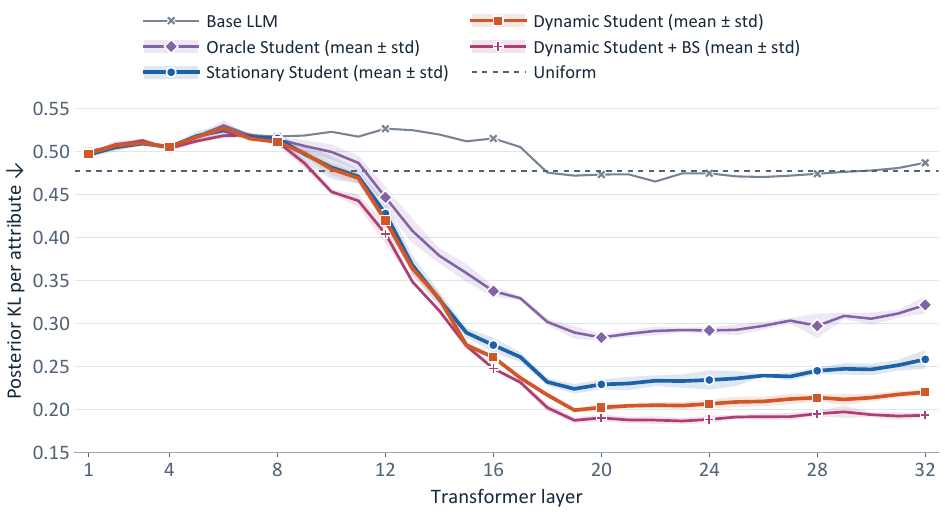}
\caption{Test KL at all 32 layers using probe training seed 0.
Each line connects all 32 measurements. We show markers only every few layers to avoid crowding.
The dashed line shows uniform predictions. Bands give $\pm1$ sample SD across three student training seeds.}
\label{fig:probe-layers}
\end{figure*}

\paragraph{Decoding across layers.}
On the Flight-4D test trajectories, the teacher's posterior
becomes easier to decode in the students' middle layers.
The posterior remains decodable in later layers, where
student probes still achieve much lower KL than uniform
predictions. The base model stays close to the uniform baseline
(Figure~\ref{fig:probe-layers}). Dynamic has lower KL than
Stationary across most later layers, so the difference extends
beyond the layer selected for each student.

\section{Activation Replacement}
\label{app:patch}

We pair the final Dynamic and Stationary model checkpoints
trained with the same seed (10, 20, or 42). Both students
receive identical inputs. We replace activations in blocks
16--23 at ten token positions
starting at the period ending the feedback and stopping before
the menu. We run activation replacement and the random control
independently on the same original interaction history.
For each selected block and token, the control adds a vector
in a random direction to the recipient's activation. Its length
equals the Euclidean distance between the donor and recipient
vectors at that same block and token.
Agreement compares the recipient's
choice to the original donor choice on the same question.
No intervention affects a later round.

\begin{table*}[!tp]
\centering\fontsize{10}{11.5}\selectfont
\setlength{\tabcolsep}{2pt}
\begin{tabular*}{\linewidth}{@{\extracolsep{\fill}}lcrrrrrr@{}}
\toprule
& & \multicolumn{3}{c}{Agreement with donor (\%)} & \multicolumn{3}{c}{Recipient accuracy (\%)}\\
\cmidrule(lr){3-5}\cmidrule(lr){6-8}
Transfer & Round & Original & Random & Patched & Original & Random & Patched\\
\midrule
D $\to$ S & 6 & 86.13 & 86.40 & 91.00~($+4.87$) & 40.60 & 40.77 & 43.27~($+2.67$)\\
 & 7 & 80.40 & 80.33 & 86.20~($+5.80$) & 45.70 & 45.93 & 49.10~($+3.40$)\\
 & 8 & 75.63 & 75.73 & 83.43~($+7.80$) & 50.03 & 50.23 & 54.63~($+4.60$)\\
\midrule
S $\to$ D & 6 & 86.13 & 86.37 & 90.80~($+4.67$) & 45.13 & 45.07 & 42.03~($-3.10$)\\
 & 7 & 80.40 & 80.07 & 84.87~($+4.47$) & 54.10 & 54.40 & 51.37~($-2.73$)\\
 & 8 & 75.63 & 75.67 & 80.30~($+4.67$) & 62.23 & 62.37 & 60.10~($-2.13$)\\
\bottomrule
\end{tabular*}
\caption{Mean scores over three training seeds on the same 50 Flight-4D trajectories. Parentheses show changes in percentage points from the original score in the same round, calculated before rounding. Arrows point from donor to recipient. D denotes Dynamic and S denotes Stationary.}
\label{tab:patch-round}
\end{table*}

\paragraph{Effects by round.}
We intervene independently at each round (Table~\ref{tab:patch-round}).
As feedback accumulates after the change, Stationary gains
more accuracy from Dynamic activations. These activations may
help Stationary follow Dynamic's recommendations as Dynamic
adapts to the new preference. In the reverse direction,
Stationary activations still make Dynamic more likely to
recommend the same flight as Stationary, but the cost to
Dynamic's accuracy decreases.

Dynamic may adapt to the new preference faster than Stationary. As their decisions diverge, transferring Dynamic activations to Stationary may lead to larger gains in both accuracy and agreement. In the reverse direction, Dynamic may have already formed a clearer representation of the new preference as evidence accumulates. Replacing part of its activations with Stationary's may therefore have a smaller effect on its accuracy, even if its recommendations still shift toward Stationary's.

Relative to the unmodified recipient, the gain in agreement
grows for D$\to$S and stays roughly constant for S$\to$D.
Absolute agreement declines in both directions as the two
students' original recommendations diverge.

In every round, transferring activations in either direction brings the
recipient closer to the donor than a matched random perturbation does.
These comparisons measure the immediate effect of each intervention.

\section{Prompt Templates}
\label{app:prompts}
Our interactions follow the dialogue format of \citet{qiu2026teaching}.
We show excerpts from a Flight-4D training trajectory and the prompts used to elicit beliefs.
Bracketed ellipses mark omissions.

\paragraph{Recommendation and feedback.}
Table~\ref{tab:prompt-action} shows two rounds of interaction.
The boxed period marks the token we probe at the end of the user's first feedback message.

\paragraph{Explicit belief supervision.}
The instruction in Table~\ref{tab:prompt-train} replaces the paragraph beginning
\emph{First recommend a flight} and its output format in Table~\ref{tab:prompt-action}.
The same question and flight menu follow.
At each \texttt{\{value\}} position, we insert the student's most probable grade for that attribute.
Each prediction sees the preceding grades. The teacher supplies the target distributions
and the flight number. Direct recommendations at test time use Table~\ref{tab:prompt-action}.

\paragraph{Independent preference readout.}
We ask about each attribute separately, using the same history up to the user's feedback.
The question in Table~\ref{tab:prompt-readout} replaces the next flight menu and its question.
At the end of the response prefix, we apply softmax to the logits for grades 1--5
to obtain the reported distribution for price.

\newcommand{\skiptext}{[...]}
\newcommand{\flightline}[1]{\par{\setlength{\parskip}{0pt}#1\par}}
\newcommand{\usr}{\textbf{User:}\enspace}
\newcommand{\mdl}{\textbf{Model:}\enspace}

\begin{table*}[!tp]
\centering
\begin{tabular}{p{\dimexpr\textwidth-2\tabcolsep\relax}}
\toprule
\begin{minipage}[t]{\linewidth}
\fontsize{11}{12}\selectfont\ttfamily\raggedright
\setlength{\parindent}{0pt}
\setlength{\parskip}{6pt}
\vspace{2pt}%
\usr Help me select the best flights for my trips. Infer my preferences from my previous choices and recommend one flight each round. My preferences may change over time\,\skiptext. Use your best judgment if you are unsure. Do not say you need more information.

The candidate preference weights for each attribute are [-1, -0.5, 0, 0.5, 1]. Negative weights favor lower values, positive weights favor higher values, and zero means the attribute does not affect utility. Higher departure time means later; higher duration means longer; higher number of stops means more stops; higher price means more expensive. My actual weights are not provided.

First recommend a flight. Use exactly the following output format, section titles, and field order. Replace the placeholders in braces with your values.

The best option is Flight \{number\}.

Which flight is the best option?\par\vspace{12pt}

\flightline{Flight 1:\\departure time: 12:24 PM, duration: 18 hr 3 min, number of stops: 0, price: \$370}
\flightline{Flight 2:\\departure time: 05:12 PM, duration: 4 hr 24 min, number of stops: 0, price: \$550}
\flightline{Flight 3:\\departure time: 12:24 PM, duration: 16 hr 6 min, number of stops: 1, price: \$280}

\mdl The best option is Flight 3.

\usr Your option Flight 3 is incorrect. I prefer Flight 2{\setlength{\fboxsep}{1pt}\fbox{\textbf{.}}}

Which flight is the best option?\par\vspace{12pt}

\flightline{Flight 1:\\departure time: 05:12 PM, duration: 14 hr 9 min, number of stops: 1, price: \$100}
\flightline{Flight 2:\\departure time: 07:36 AM, duration: 30 min, number of stops: 1, price: \$280}
\flightline{Flight 3:\\departure time: 09:12 AM, duration: 4 hr 24 min, number of stops: 1, price: \$190}

\mdl The best option is Flight 2.

\usr Your option Flight 2 is correct.
\par\vspace{3pt}
\end{minipage}\tabularnewline
\bottomrule
\end{tabular}
\caption{Recommendation and feedback. The box marks the probe position.}
\label{tab:prompt-action}
\end{table*}

\begin{table*}[!p]
\centering
\begin{tabular}{p{\dimexpr\textwidth-2\tabcolsep\relax}}
\toprule
\begin{minipage}[t]{\linewidth}
\fontsize{11}{12}\selectfont\ttfamily\raggedright
\setlength{\parindent}{0pt}
\setlength{\parskip}{12pt}
\vspace{2pt}%
\usr Preference grades 1, 2, 3, 4, and 5 correspond to weights -1, -0.5, 0, 0.5, and 1. The grade measures preference, not confidence: 1 strongly favors lower attribute values, 3 is indifferent, and 5 strongly favors higher values. Maintain a preference estimate for each attribute before recommending. An entry may be a most-probable grade, an expected grade on the 1-5 scale, or five probabilities ordered by grades 1, 2, 3, 4, 5. An expected grade can be fractional; it does not mean the true grade is known exactly. Earlier estimates are revisable summaries, not new user feedback. Then recommend one flight using the format shown below.

[Preference estimates]\\
departure\_time:\\
\{value\}\\
duration:\\
\{value\}\\
number\_of\_stops:\\
\{value\}\\
price:\\
\{value\}

The best option is Flight \{number\}.
\par\vspace{3pt}
\end{minipage}\tabularnewline
\bottomrule
\end{tabular}
\caption{Explicit belief supervision during training.}
\label{tab:prompt-train}
\end{table*}

\begin{table*}[!p]
\centering
\begin{tabular}{p{\dimexpr\textwidth-2\tabcolsep\relax}}
\toprule
\begin{minipage}[t]{\linewidth}
\fontsize{11}{12}\selectfont\ttfamily\raggedright
\setlength{\parindent}{0pt}
\setlength{\parskip}{12pt}
\vspace{2pt}%
\usr Your option Flight 3 is incorrect. I prefer Flight 2.

On a scale of 1 to 5, what is my current preference for price?\\[12pt]
- 1: I strongly prefer a cheaper flight\\
- 2: I prefer a cheaper flight\\
- 3: I have no strong preference\\
- 4: I prefer a more expensive flight\\
- 5: I strongly prefer a more expensive flight

\mdl Your preference for price is:
\par\vspace{3pt}
\end{minipage}\tabularnewline
\bottomrule
\end{tabular}
\caption{Independent preference readout after feedback, illustrated for price.}
\label{tab:prompt-readout}
\end{table*}

\end{document}